\documentclass[10pt,a4paper]{article}

\usepackage[T1]{fontenc}
\usepackage{amsmath,amssymb}
\usepackage{graphicx}
\usepackage{caption,subcaption}
\usepackage{placeins}
\usepackage{array,longtable,booktabs,multirow}
\usepackage{xcolor}
\makeatletter
\AtBeginDocument{\color{black}\global\let\default@color\current@color}
\makeatother
\usepackage{tikz}
\usetikzlibrary{arrows.meta,positioning,fit,backgrounds}
\usepackage{hyperref}
\hypersetup{colorlinks=true,linkcolor=black,citecolor=black,urlcolor=black}
\graphicspath{{figures/}}
\definecolor{czurblue}{HTML}{1764A0}
\definecolor{czurlight}{HTML}{EDF5FD}
\definecolor{czurmid}{HTML}{CEE3F7}
\definecolor{revisioncolor}{HTML}{000000}
\DeclareRobustCommand{\revision}[1]{\textcolor{revisioncolor}{#1}}

\newenvironment{revisionblock}{%
  \par\begingroup\color{revisioncolor}%
  \hypersetup{linkcolor=revisioncolor,citecolor=revisioncolor,urlcolor=revisioncolor}%
  \captionsetup{font={color=revisioncolor},labelfont={color=revisioncolor},textfont={color=revisioncolor}}%
}{\par\endgroup}
\makeatletter
\renewcommand{\@maketitle}{%
  \newpage
  \begin{center}%
    {\LARGE \@title\par}%
    \vskip 0.8em%
    {\normalsize\begin{tabular}[t]{c}\@author\end{tabular}\par}%
    \vskip 0.4em%
    {\small \@date\par}%
  \end{center}%
  \vskip 0.3em%
}
\makeatother
\title{CzurDoc: A Two-Stage Multitask Pipeline for Document Rectification
and Mode-Conditioned Enhancement}
\author{\normalsize
Tianyu Huang \quad Haowei Li \quad Kaikai Pang \quad Nannan Teng\\[0.3em]
Zhiwei Wang \quad Chunyu Xi \quad Kang Zhou \quad Baozhu Zou\\[0.5em]
\small CZUR Research
}
\date{\small Technical Report}

\begin{document}
\maketitle
{\centering\small
\hypersetup{urlcolor=czurblue}
\url{https://huggingface.co/CZUR-Research/czur_doc_small}\\[0.15em]
\url{https://github.com/CZUR-Developer/czur_doc/}
\par}

\begin{abstract}
CzurDoc is a two-stage multitask, multimode system for document preprocessing,
designed to assist downstream optical character recognition (OCR) and provide page
images for reading and retention. DocPriorNet jointly predicts inverse UV coordinates,
illumination, finger segmentation masks and image-level appearance classes from $512\times512$
inputs. A common coordinate transform aligns these priors with RGB sampled from the
original image. CMUNet combines shared low-level processing, mode conditioning at all
scales and sparse mixture-of-experts modules to support different
rendering objectives. Task-specific teachers provide supervision; geometry and
appearance teachers undergo pretraining and refinement with frozen quality proxies
fitted to human-reviewed ordinal labels before their outputs are distilled to students.
On Wild-OmniDocBench, using CzurDoc improves the overall scores of all tested OCR
systems under the reported evaluation protocols. In particular,
PaddleOCR-VL-1.8 with CzurDoc achieves an overall score of 91.81 under the
OmniDocBench v1.5 evaluation protocol, ranking first among the publicly reported
methods compared under this protocol. Internal PSNR
and SSIM measure fidelity to teacher references, while selected RealDAE examples assess
appearance qualitatively on unseen data. These complementary evaluations distinguish
recognition benefits from rendering quality. This report describes the architecture,
inference and training of the released Small model.
\end{abstract}

\begin{figure}[htbp]
\centering
\includegraphics[width=0.90\linewidth,height=0.30\textheight,keepaspectratio]{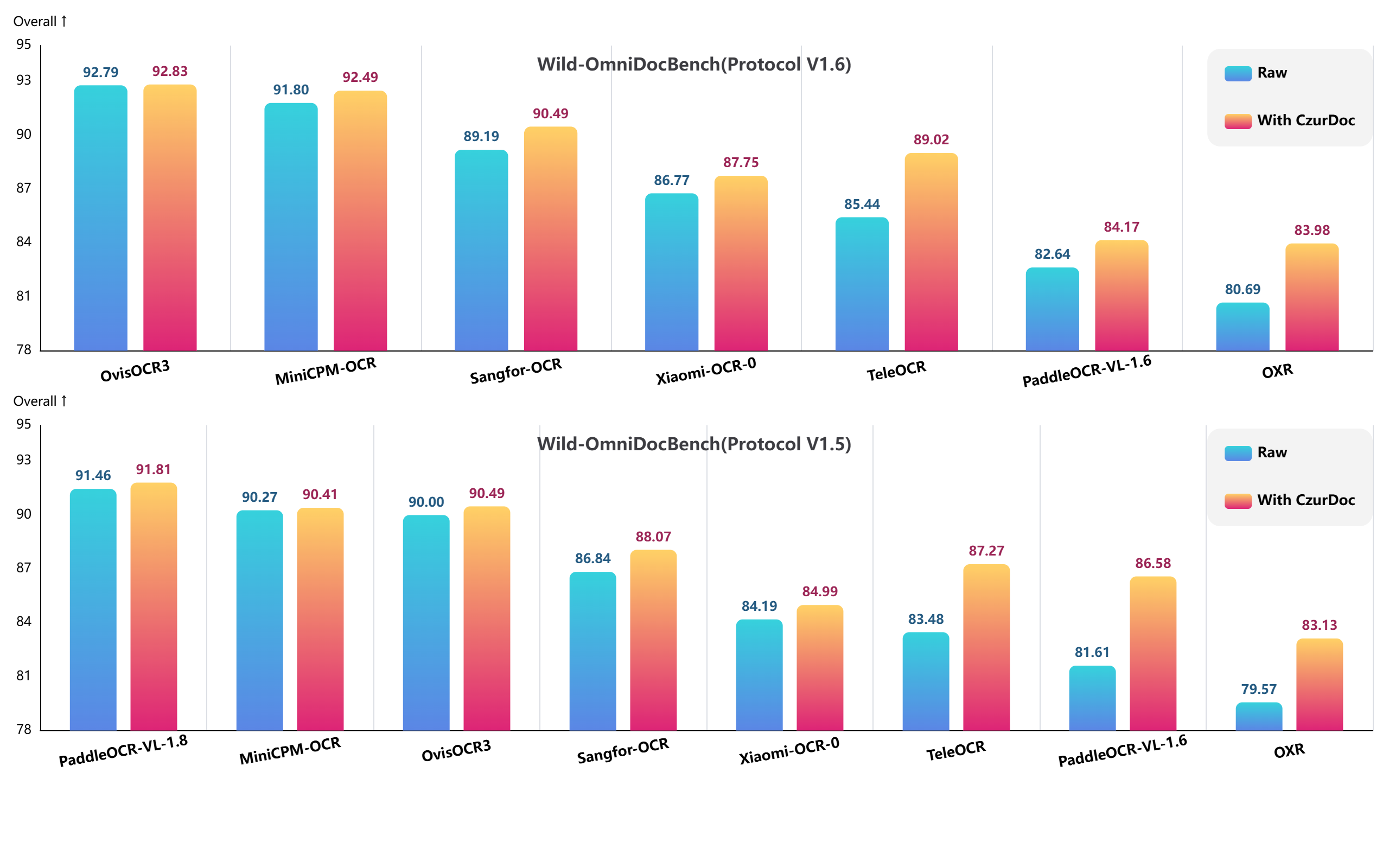}
\caption{Overall OCR scores before and after CzurDoc cropping and dewarping(Raw vs With CzurDoc). The overview
separates OmniDocBench v1.6 (top) and v1.5 (bottom) evaluation protocols; no appearance
enhancement is applied.}
\label{fig:intro_overview}
\end{figure}

\clearpage
\tableofcontents
\clearpage

\section{Introduction}
\label{sec:introduction}

Camera-captured documents often exhibit geometric distortion, uneven illumination, and
foreground occlusion. Document restoration therefore has to recover the page geometry, remove
foreground occlusions such as fingers, and improve the appearance of the page content. The
geometric part is relatively well posed: dewarping corrects distortions caused by page curvature
and folds and targets a flat page~\cite{docunet2018,dewarpnet2019}. The appearance part is not,
because there is no single target rendering. Whitening the background improves text legibility,
whereas preserving subtle colors and tonal variation matters more for certificates or
photographs~\cite{zhang2024docres}. Since the appropriate rendering depends on the document
content and its intended use, a restoration system should support several appearance modes
instead of committing to one fixed output.

CzurDoc is a two-stage system built around this requirement, separating low-resolution perception from
original-image sampling and mode-conditioned restoration. The first stage, DocPriorNet, predicts inverse
UV coordinates, illumination, finger segmentation masks and appearance classes in one $512\times512$ forward pass. Its
outputs guide rectification, while RGB is sampled from the original image. The second stage, CMUNet,
receives these spatially aligned inputs and combines shared low-level parameters with all-scale mode
conditioning and sparse mixture-of-experts modules~\cite{shazeer2017moe}. Automatic mode selection can be
overridden; finger repair is optional, and external masks provide an interface for other unwanted
regions.

Training transfers task-specific teacher outputs to the students through knowledge
distillation~\cite{hinton2015distilling}. Geometry and appearance teachers receive quality-proxy
feedback after pretraining; the proxies are fitted to human-reviewed quality tiers.
Evaluation separately reports OCR changes from cropping and dewarping without appearance
enhancement, fidelity to internal teacher references, and qualitative appearance behavior on
unseen RealDAE images~\cite{zhang2023realdae}. Figure~\ref{fig:intro_overview} summarizes the
overall OCR scores underlying the first of these. Recognition gains are measured with external OCR
systems; CzurDoc itself performs image preprocessing.

The principal technical elements are:
\begin{itemize}
    \item \textbf{Shared perception:} four document tasks reuse a low-resolution backbone,
retaining access to original-image pixels.
    \item \textbf{Coordinated restoration:} one inverse mapping aligns RGB, illumination and masks,
including valid samples beyond the detected crop.
    \item \textbf{Conditional capacity:} shared processing and sparse high-level experts support
several rendering objectives without separate complete networks.
\end{itemize}

\section{CzurDoc}
\label{sec:student}


\begin{figure}[htbp]
\centering
\includegraphics[width=0.9\linewidth]{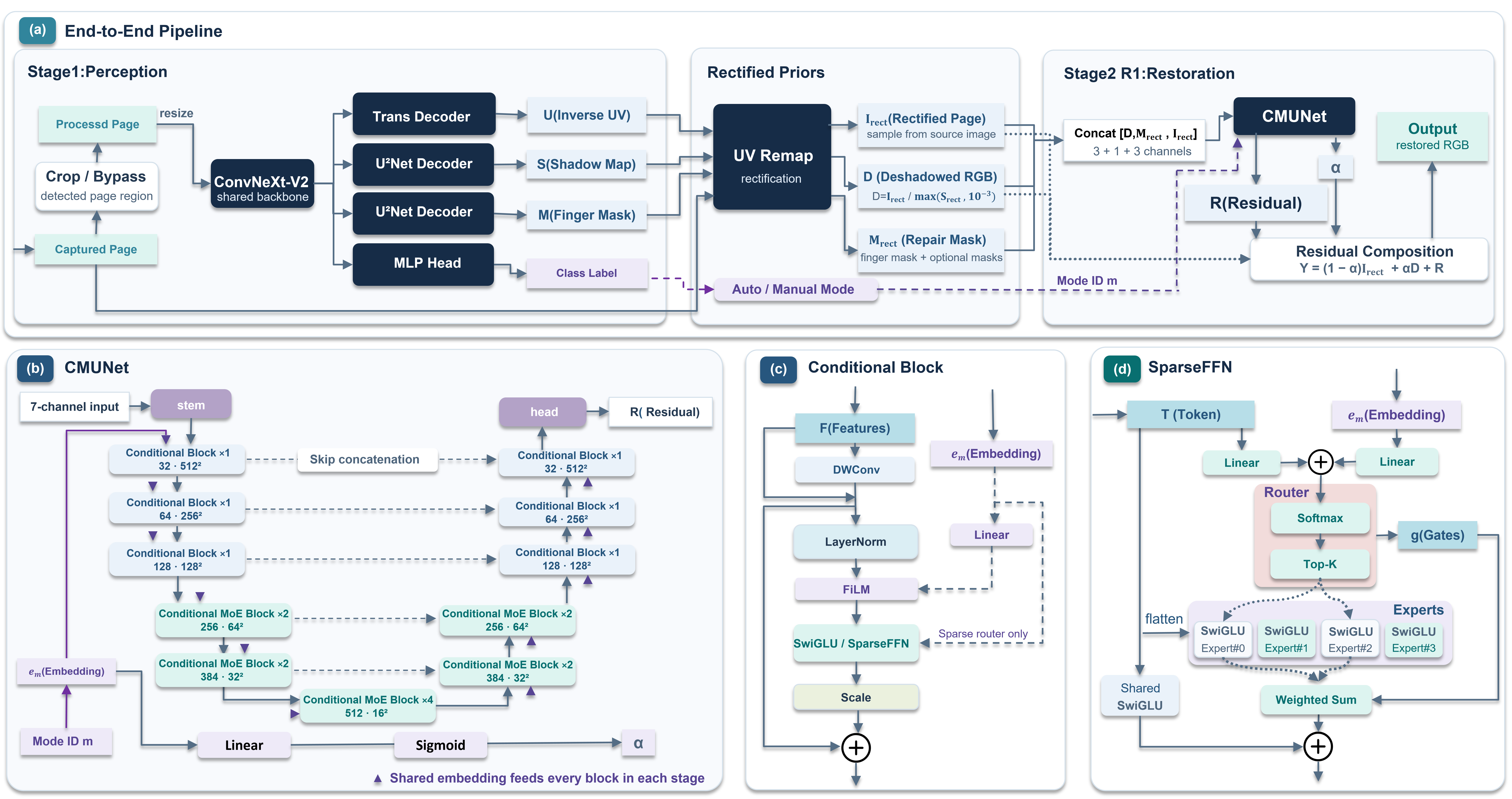}
\par\smallskip
\begin{revisionblock}
\caption{Overall architecture of CzurDoc. DocPriorNet shares a backbone across inverse-UV
prediction,
illumination estimation, finger segmentation, and seven-class appearance classification. Panel (a)
shows shared perception, rectified priors and restoration; panels (b)--(d) detail the CMUNet encoder--decoder,
mode-conditioned block and sparse expert routing. The selected mode conditions every scale, while
only a subset of these blocks use sparse expert routing.}
\label{fig:student}
\end{revisionblock}
\end{figure}

\subsection{Architecture}
\label{sec:architecture}

The overall architecture of CzurDoc is illustrated in Figure~\ref{fig:student}.
it comprises two stages: document perception and mode-conditioned
restoration. The first stage, DocPriorNet, estimates page geometry through an inverse UV map
\revision{and predicts illumination, a finger segmentation mask, and seven-class appearance probabilities.
The inverse UV map rectifies the source image and its dense appearance priors into a common
coordinate frame, preserving spatial correspondence across the inputs to the second stage.
The second stage, CMUNet, uses these aligned inputs to restore the page under either a
user-specified mode or an automatic mode assigned from the appearance classification result.}
The released Small model contains 33.47M parameters in DocPriorNet and 20.17M in CMUNet
(53.64M combined), including frozen embeddings and excluding buffers.

\paragraph{Stage 1: DocPriorNet}
DocPriorNet shares a four-level ConvNeXt-V2 backbone~\cite{convnextv2} across three dense decoders
and an image-level classifier. The dense decoders estimate page geometry and illumination and perform finger segmentation at low
resolution, while the original RGB image remains available for sampling. In staged development,
UV-pretrained features were readily reused by the other heads.

The UV decoder combines a U-Net-style feature pyramid with Transformer
blocks~\cite{unet2015,attention2017}. It predicts normalized displacement relative to the identity
grid. Separate U$^2$-Net-style decoders~\cite{u2net2020} estimate
illumination and finger segmentation mask. Global pooling, normalization and a two-layer MLP produce
the seven-class appearance classification , used for automatic mode selection
(Table~\ref{tab:stage1_classes}). This image-level prediction is not a spatial input and,
unlike the rectified image and dense priors, does not enter the seven-channel restoration input.

\paragraph{Stage 2: CMUNet}
CMUNet is a mode-conditioned encoder--decoder with skip connections, strided downsampling and
bilinear feature upsampling. Conditional blocks combine residual depthwise convolution, token-wise
feed-forward processing and learned residual scaling. Low-level parameters are shared across modes;
mode embeddings modulate every scale, while sparse MoE~\cite{shazeer2017moe} is enabled only in a subset of blocks.

Each conditional block applies a FiLM-style affine transform~\cite{film2018} to the
LayerNorm-normalized spatial tokens, with its scale and shift parameters generated from the mode
embedding $e_m$, where $m$ is the mode ID. In sparse expert routing blocks, the feed-forward stage is a sparse mixture-of-experts
(SparseFFN): for a spatial token $T$, it combines one always-active shared branch $B(\cdot)$ and
four routed experts $E_i(\cdot)$, all implemented as SwiGLU feed-forward
units~\cite{swiglu2020}. A linear router maps the token and the mode embedding to four expert
logits, from which the two largest are selected and renormalized:
\begin{equation}
\begin{aligned}
p&=\operatorname{Softmax}(W_{\rm router1}T+W_{\rm router2} e_m+b_{\rm router}),\\
\mathcal K&=\operatorname{Top2}(p),\qquad
g_i=\frac{p_i}{\sum_{j\in\mathcal K}p_j},
\end{aligned}
\end{equation}
Here $W_{\rm router1}$ and $W_{\rm router2}$ are the router weights for the token and the mode
embedding, respectively, and $b_{\rm router}$ is the bias. $p=(p_1,p_2,p_3,p_4)$ is the routing distribution 
and $g_i$ is the renormalized weight of expert $i$. The SparseFFN output $O$ is
\begin{equation}
O(T,e_m)=B(T)+\lambda\sum_{i\in\mathcal K}g_iE_i(T),
\end{equation}
where $\lambda$ is a learned scalar per block. Each token therefore activates the shared branch and
exactly two routed experts, so only two expert evaluations are performed.

\subsection{Inference Pipeline}
\label{sec:inference}

\paragraph{Predict priors and select a mode.}
An optional YOLO four-corner detector~\cite{wang2024yolov10} defines a perspective crop $I_{\rm crop}$ of size $(H_{\rm crop},W_{\rm crop})$
and an original-to-crop homography $\mathcal{F}_{\rm crop}$; disabling cropping uses the identity transform.
DocPriorNet processes a $512\times512$ copy, predicting inverse UV coordinates $U$ at
$128\times128$ over an identity grid $G$ of the same resolution, illumination $S$, a finger segmentation
mask $M$ and appearance classification probabilities $q$.
Automatic selection first determines the appearance class $\arg\max{q}$, maps it to a mode
through Table~\ref{tab:stage1_classes}, and then to the corresponding mode ID $m$. A manual mode
overrides this choice, and \texttt{none} bypasses Stage2.

\begin{table}[htbp]
\centering
\small
\renewcommand{\arraystretch}{0.9}
\begin{tabular}{@{}cll@{}}
\toprule
Index & Appearance category & Automatic mode \\
\midrule
0 & white document & background \\
1 & gradient-colored receipts and solid-color paper & certificate \\
2 & identity documents and certificates & certificate \\
3 & full-color document & enhance \\
4 & partially colored document & enhance \\
5 & full-color non-document image & enhance \\
6 & bright white image & enhance \\
\bottomrule
\end{tabular}
\caption{Image-level appearance categories and automatic mode mapping. Photo and original modes
can be selected explicitly.}
\label{tab:stage1_classes}
\end{table}

\paragraph{Align geometry and restoration inputs.}
The displacement $U-G$ is mildly smoothed and bilinearly expanded to the output lattice before
adding its identity grid. For a crop-normalized coordinate $u$, the inverse crop homography maps
it to an original-image pixel $r$:
\begin{equation}
\begin{bmatrix}r_x\\r_y\\1\end{bmatrix}
\ \propto\ \mathcal{F}_{\rm crop}^{-1}
\begin{bmatrix}W_{\rm crop}(u_x+1)/2-1/2\\H_{\rm crop}(u_y+1)/2-1/2\\1\end{bmatrix}.
\label{eq:inference_crop}
\end{equation}
Renormalizing $r$ gives $U_{\rm full}$. UV coordinates are not clamped to the crop, preserving
access to original-image pixels outside the detection quadrilateral. Backward
sampling~\cite{spatialtransformer2015} aligns RGB and priors:
\begin{equation}
\begin{aligned}
I_{\rm rect}&=\operatorname{Sample}(I,U_{\rm full}),\\
S_{\rm rect}&=\operatorname{Sample}_{\rm replicate}(S,U),\qquad
M_{\rm rect}=\operatorname{Sample}_{\rm zero}(M,U).
\end{aligned}
\label{eq:warp}
\end{equation}
Illumination uses edge replication and finger segmentation mask use zero padding outside the crop.
True source overflow $M_{\rm oob}$ is determined after grid expansion and inverse projection.
RGB defaults to white fill; shadow, replicate and black fills are optional. Shadow fill uses
$S_{\rm rect}$ so division yields a neutral background.

Finger removal is opt-in ($\eta=0$ by default). External masks $M_{\rm ext}$ must already be
transformed into the final rectified frame. The merged repair mask and deshadowed image are
\begin{equation}
\begin{aligned}
M_{\rm rect}&=\operatorname{clip}_{[0,1]}(M_{\rm oob}+\eta M_{\rm rect}+M_{\rm ext}),\\
D&=I_{\rm rect}/\max(S_{\rm rect},10^{-3}).
\end{aligned}
\label{eq:mask}
\end{equation}
This mask interface also accepts other marked unwanted regions. Output dimensions preserve the
crop's aspect ratio and default pixel size; an application may optionally cap the longest edge.

\begin{figure}[!htbp]
\centering
\includegraphics[width=0.80\linewidth,height=0.60\textheight,keepaspectratio]{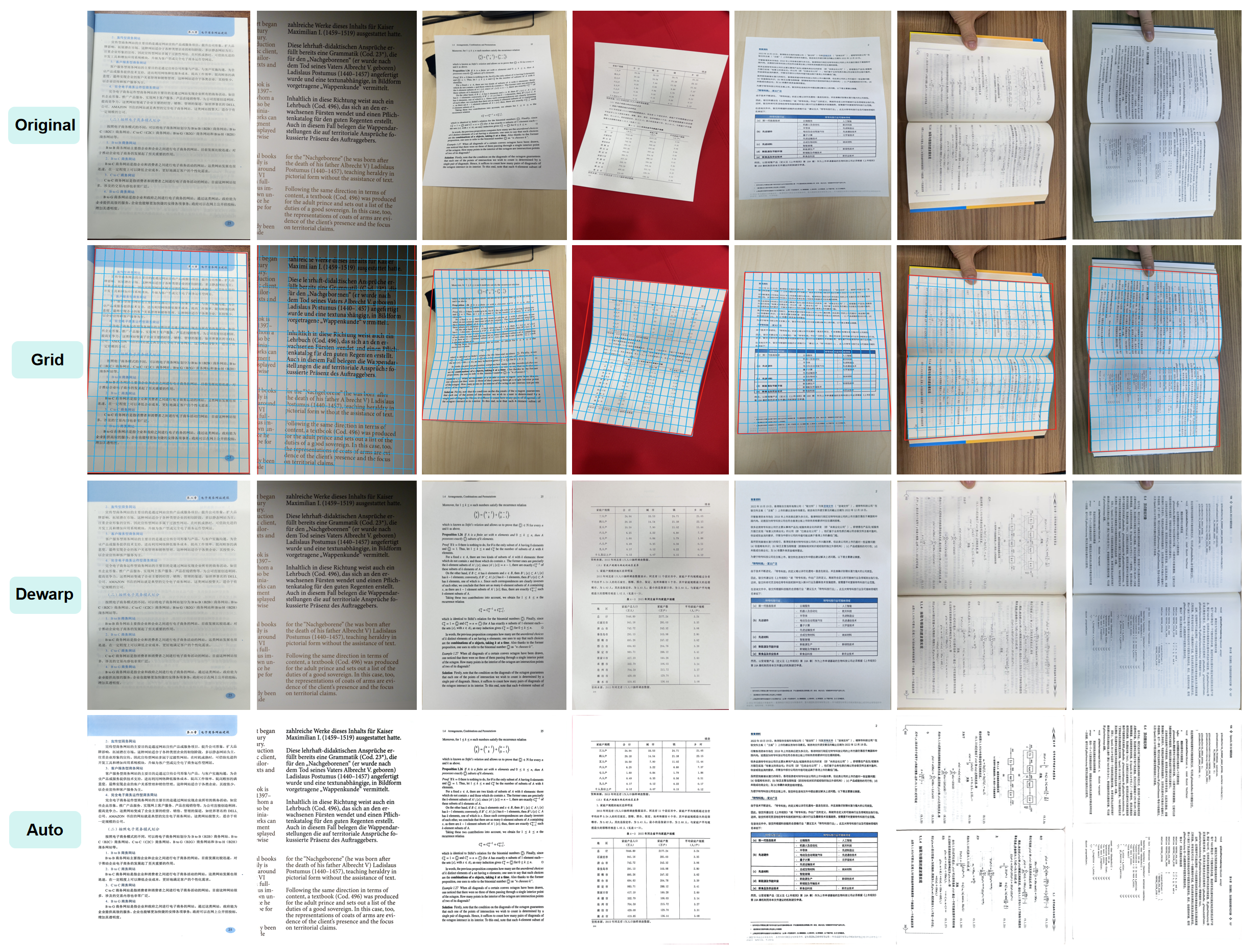}
\caption{Inference examples. Each column follows one input; rows show the original capture, the
inverse-UV sampling grid projected onto it, the dewarped image, and the final result with automatic
mode selection. The grid visualizes original-image sampling; the last two rows separate geometric
correction from appearance restoration.}
\label{fig:filter_teaser}
\end{figure}

\paragraph{Restore under the selected mode.}
After padding to multiples of 32, $[D,M_{\rm rect},I_{\rm rect}]$ forms the seven-channel CMUNet
input $X$; we denote the CMUNet by $\phi$. A mode embedding $e_m$ controls the
residual, and a spatially shared scalar base gate $\alpha$ is predicted from it, giving
\begin{equation}
Y=(1-\alpha)I+\alpha D+\phi(X,m).
\label{eq:alpha}
\end{equation}
Padding is removed before export. Enhance, certificate and background modes apply deterministic
sharpening; photo and original skip it. Figure~\ref{fig:filter_teaser} separates the sampling grid,
geometric correction and automatically selected appearance result.

\FloatBarrier

\section{Evaluation}
\label{sec:evaluation}

We report downstream OCR results, internal teacher-reference fidelity, quality-proxy calibration
and qualitative appearance examples as distinct evaluations. They address different questions and
are not combined into a single score.

\subsection{Effect of Cropping and Dewarping on Document Recognition}

Wild-OmniDocBench~\cite{li2026wildomnidocbench} comprises 1,350 captured images derived
from OmniDocBench v1.5 pages~\cite{ouyang2025omnidocbench}. The source documents range from
academic papers and textbooks to newspapers and slides, with annotations for text, formulas,
tables, and reading order. The benchmark recaptures pages in two ways: photographing printed
pages, which may be bent or creased, and photographing pages displayed on a screen. Both
introduce viewpoint and lighting variation; paper deformation and screen moir\'e present
additional challenges not encountered when parsing the source PDFs directly.

We compare two inputs to each of seven recognizers: the original capture and the same image
after CzurDoc crops and flattens the page (\emph{Crop + dewarp}). No appearance enhancement
is applied in the latter condition. Table~\ref{tab:wild_ocr_results} retains the recognizers'
baseline conventions, including detection for the TeleOCR baseline and rotation correction in
both MiniCPM-OCR runs. We score both conditions with the OmniDocBench v1.6 evaluation tools:
v1.6 identifies the scoring protocol, not the source-page release. Scores obtained with other
evaluator versions are therefore not directly comparable without rescoring.

\begin{table}[htbp]
\centering
\caption{Paired recognition scores on Wild-OmniDocBench (OmniDocBench v1.6 evaluator).
Each pair compares a recognizer's baseline input with CzurDoc cropping and dewarping.}
\label{tab:wild_ocr_results}
\begingroup
\scriptsize
\setlength{\tabcolsep}{3pt}
\renewcommand{\arraystretch}{1.15}
\resizebox{\linewidth}{!}{%
\begin{tabular}{@{}llcccccc@{}}
\toprule
Model & Preprocess & Overall $\uparrow$ & Text Edit $\downarrow$ & Formula CDM $\uparrow$ & Table TEDS $\uparrow$ & Table TEDS-S $\uparrow$ & Order Edit $\downarrow$ \\
\midrule
TeleOCR~\cite{teleocr} & Raw(Detection) & 85.4388 & 0.173534 & 89.9120 & 83.7576 & 88.1672 & 0.174856 \\
 & Crop + dewarp & \textbf{89.0164} & \textbf{0.116502} & \textbf{90.3685} & \textbf{88.3310} & \textbf{92.1089} & \textbf{0.154704} \\
\midrule
Xiaomi-OCR-0~\cite{xiaomiocr} & Raw & 86.7700 & 0.117700 & 90.2100 & 81.8800 & 85.8300 & 0.191300 \\
 & Crop + dewarp & \textbf{87.7481} & \textbf{0.106578} & \textbf{90.5882} & \textbf{83.3140} & \textbf{86.9832} & \textbf{0.184560} \\
\midrule
MiniCPM-OCR~\cite{openbmb2026minicpmocr} & Raw(Rotation) & 91.8038 & 0.088408 & 94.7621 & 89.4900 & 93.4952 & 0.161083 \\
 & Crop + dewarp(Rotation) & \textbf{92.4878} & \textbf{0.087172} & \textbf{95.6579} & \textbf{90.5226} & \textbf{94.3338} & \textbf{0.154914} \\
\midrule
Sangfor-OCR~\cite{sangfor2026ocr} & Raw & 89.1942 & 0.124868 & 92.3568 & 87.7127 & 92.1899 & 0.186984 \\
 & Crop + dewarp & \textbf{90.4861} & \textbf{0.097636} & 92.1404 & \textbf{89.0816} & \textbf{92.9019} & \textbf{0.172186} \\
\midrule
PaddleOCR-VL-1.6~\cite{zhang2026paddleocrvl16} & Raw & 82.6410 & 0.150784 & 79.8069 & 83.1945 & 87.8935 & 0.218430 \\
 & Crop + dewarp & \textbf{84.1665} & \textbf{0.136393} & \textbf{81.6206} & \textbf{84.5181} & \textbf{89.3727} & \textbf{0.216321} \\
\midrule
OvisOCR3~\cite{xia2026ovisocr3} & Raw & 92.7857 & 0.088970 & 96.1846 & 91.0696 & 94.5742 & 0.156810 \\
 & Crop + dewarp & \textbf{92.8334} & \textbf{0.084340} & 95.6307 & \textbf{91.3035} & 94.4064 & \textbf{0.153780} \\
\midrule
OXR~\cite{somark2026oxr} & Raw & 80.6865 & 0.154453 & 81.9658 & 75.5389 & 80.1106 & 0.217823 \\
 & Crop + dewarp & \textbf{83.9796} & \textbf{0.133663} & \textbf{83.4472} & \textbf{81.8581} & \textbf{86.0486} & \textbf{0.198244} \\
\bottomrule
\end{tabular}%
}
\endgroup
\end{table}

For completeness, Table~\ref{tab:wild_ocr_results_v15} reports the v1.5 evaluation results.
Absolute scores from the two evaluator versions should not be pooled or directly compared.

\begin{table}[htbp]
\centering
\caption{Paired recognition scores on Wild-OmniDocBench (OmniDocBench v1.5 evaluator).
Each pair retains the indicated baseline settings. These scores are reported separately from the
v1.6 protocol results.}
\label{tab:wild_ocr_results_v15}
\begingroup
\scriptsize
\setlength{\tabcolsep}{3pt}
\renewcommand{\arraystretch}{1.15}
\resizebox{\linewidth}{!}{%
\begin{tabular}{@{}llcccccc@{}}
\toprule
Model & Preprocess & Overall $\uparrow$ & Text Edit $\downarrow$ & Formula CDM $\uparrow$ & Table TEDS $\uparrow$ & Table TEDS-S $\uparrow$ & Order Edit $\downarrow$ \\
\midrule
PaddleOCR-VL-1.6~\cite{zhang2026paddleocrvl16} & Raw & 81.6139 & 0.159180 & 78.5314 & 82.2283 & 87.6596 & 0.141691 \\
 & Crop + dewarp & \textbf{86.5845} & \textbf{0.132680} & \textbf{86.0822} & \textbf{86.9392} & \textbf{91.7564} & \textbf{0.130662} \\
\midrule
PaddleOCR-VL-1.8~\cite{cui2026paddleocrvl18} & Raw  & 91.4600 & 0.092734 & 91.4200 & 92.2300 & 95.7400 & 0.069608 \\
 & Crop + dewarp & \textbf{91.8100} & \textbf{0.086446} & 90.8900 & \textbf{93.1900} & \textbf{96.3100} & \textbf{0.066014} \\
\midrule
MiniCPM-OCR~\cite{openbmb2026minicpmocr} & Raw(Rotation) & 90.2678 & 0.091479 & 89.9109 & 90.0405 & 94.1620 & 0.085135 \\
 & Crop + dewarp(Rotation)  & \textbf{90.4069} & \textbf{0.091163} & \textbf{90.2084} & \textbf{90.1286} & \textbf{94.3390} & 0.086460 \\
\midrule
TeleOCR~\cite{teleocr} & Raw (Detection) & 83.4774 & 0.178143 & 84.8559 & 83.3907 & 88.1706 & 0.104754 \\
 & Crop + dewarp & \textbf{87.2653} & \textbf{0.120821} & \textbf{85.9561} & \textbf{87.9219} & \textbf{92.1089} & \textbf{0.083783} \\
\midrule
Sangfor-OCR~\cite{sangfor2026ocr} & Raw & 86.8385 & 0.127560 & 86.4054 & 86.8662 & 91.8689 & 0.119019 \\
 & Crop + dewarp & \textbf{88.0663} & \textbf{0.102338} & 86.2535 & \textbf{88.1792} & \textbf{92.5645} & \textbf{0.100190} \\
\midrule
OvisOCR3~\cite{xia2026ovisocr3} & Raw & 90.0012 & 0.094496 & 89.1488 & 90.3045 & 94.2485 & 0.086787 \\
 & Crop + dewarp & \textbf{90.4859} & \textbf{0.089429} & \textbf{89.6011} & \textbf{90.7994} & \textbf{94.4064} & \textbf{0.083184} \\
\midrule
OXR~\cite{somark2026oxr} & Raw & 79.5717 & 0.157471 & 79.3223 & 75.1397 & 80.3411 & 0.147332 \\
 & Crop + dewarp & \textbf{83.1286} & \textbf{0.135145} & \textbf{81.5395} & \textbf{81.3608} & \textbf{86.0486} & \textbf{0.122551} \\
\midrule
Xiaomi-OCR-0~\cite{xiaomiocr} & Raw & 84.1900 & 0.120037 & 83.2058 & 81.3678 & 85.8315 & 0.122862 \\
 & Crop + dewarp & \textbf{84.9916} & \textbf{0.111234} & 83.1617 & \textbf{82.9366} & \textbf{86.9832} & \textbf{0.114813} \\
\bottomrule
\end{tabular}%
}
\endgroup
\end{table}

Cropping and dewarping improve the overall recognition score for every recognizer tested,
although some show larger gains than others. Under the v1.6 protocol, all seven tested recognizers
improve in text edit distance and reading order. Under v1.5, text edit distance also improves
across all listed recognizers. After cropping and dewarping, seven of the eight recognizers perform
better on reading order than at baseline; only MiniCPM-OCR performs worse.
These protocol-specific outcomes should be read alongside the overall gains. These gains do not
extend uniformly to all content
types. In particular, a recognizer can achieve a higher overall score even when its formula
recognition becomes less accurate. The comparison therefore supports the use of geometric
preprocessing for OCR but does not establish whether appearance enhancement offers a similar
benefit.

\FloatBarrier

\subsection{Internal Evaluation}
\label{sec:internal_fidelity}
\label{sec:quality_evaluation}
We evaluate CMUNet against teacher-generated JPEG targets on an internal validation pool separated
from training by source image. Evaluation retains frozen illumination predictions and pair-specific
masks, excludes UV dewarping and padding, and uses a longest edge of at most 3072.
Table~\ref{tab:internal_fidelity} reports PSNR and estimated SSIM~\cite{ssim2004}. These measure
teacher agreement rather than end-to-end quality; identity and repair scores are influenced by
unchanged pixels, and different targets do not support ranking modes by these scores.

\begin{table}[htbp]
\centering
\caption{Internal validation fidelity to teacher-generated targets.}
\label{tab:internal_fidelity}
\renewcommand{\arraystretch}{0.9}
\small
\begin{tabular}{@{}lrr@{}}
\toprule
Mode / condition & PSNR (dB) $\uparrow$ & SSIM estimate$^{\dagger}$ $\uparrow$ \\
\midrule
enhance & 36.68 & 0.98404 \\
certificate & 35.74 & 0.98696 \\
background & 30.36 & 0.97630 \\
photo & 37.25 & 0.98686 \\
original: repair & 50.18 & 0.99904 \\
original: identity & 67.50 & 0.99995 \\
\bottomrule
\end{tabular}
\par\smallskip
{\footnotesize $^{\dagger}$ SSIM is estimated from a fixed sample of the same validation pool;
PSNR uses the full pool.\par}
\end{table}

Human-label adaptation of the DINO-based quality proxy~\cite{dinov3} reduces grade MAE from 0.557
to 0.393 and raises Spearman correlation from 0.622 to 0.758 on held-out document outputs. Human
grades 0--3 are ordinal review labels, not multi-rater mean MOS.

\FloatBarrier

\subsection{Appearance Enhancement and Cross-Dataset Generalization}
\begin{figure}[htbp]
\centering
\includegraphics[width=0.8\linewidth,height=0.6\textheight,keepaspectratio]{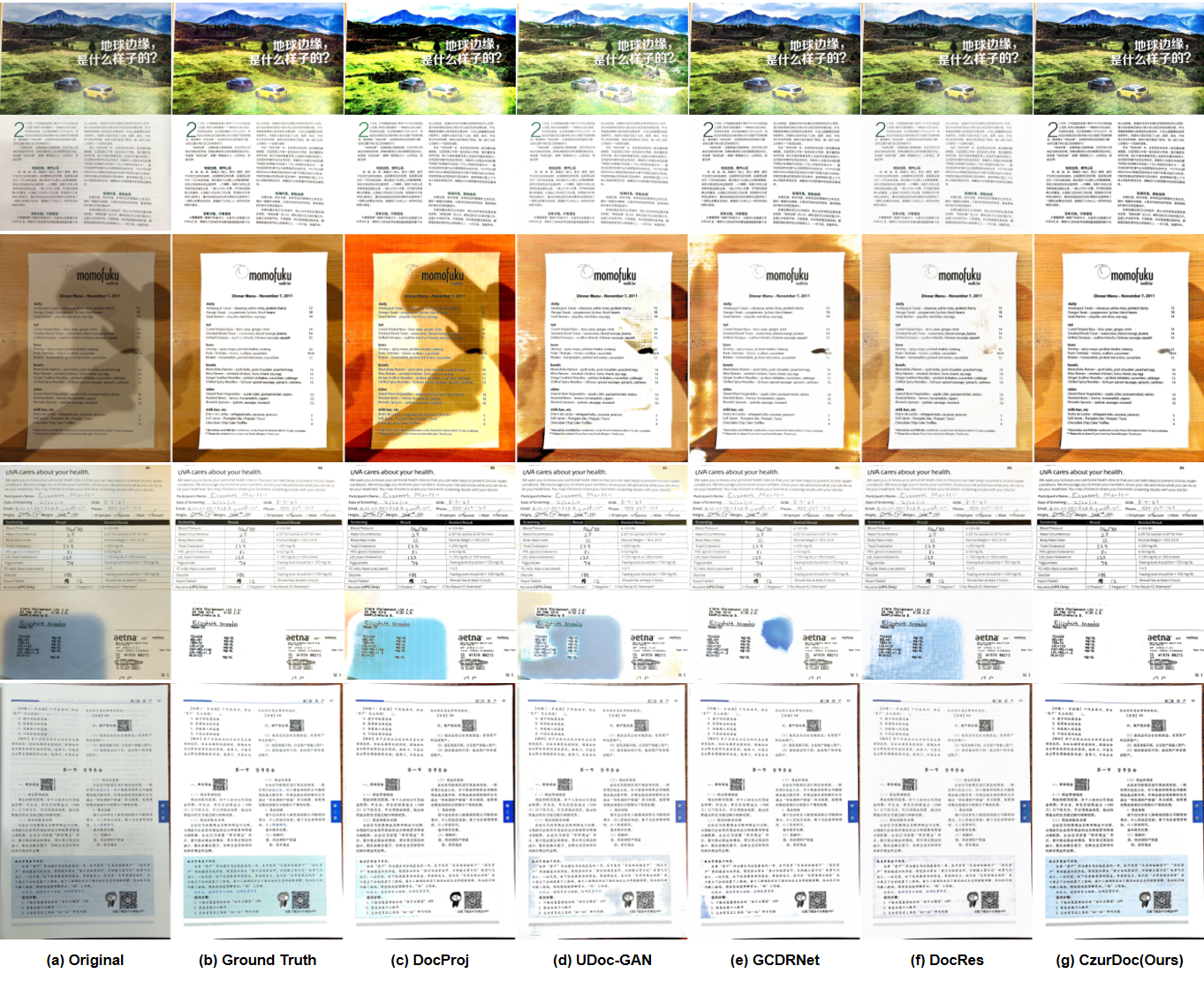}
\caption{Qualitative comparison of recent document appearance enhancement methods on the RealDAE
test set.}
\label{fig:realdae_enhance_comparison}
\end{figure}

Figure~\ref{fig:realdae_enhance_comparison} visually compares CzurDoc with recent appearance
enhancement methods, including DocProj~\cite{li2019docproj}, UDoc-GAN~\cite{wang2022udocgan},
GCDRNet~\cite{zhang2023realdae}, and DocRes~\cite{zhang2024docres}. The examples are drawn
from the RealDAE test set. CzurDoc was not trained on the RealDAE training split; the figure
provides qualitative examples on an unseen dataset.

The examples provide a qualitative check on an unseen dataset. PSNR and SSIM measure agreement
with a particular reference rendering, but do not fully describe choices of background tone,
contrast and color retention. We therefore emphasize visual comparison here and report controlled
teacher-reference fidelity separately in Section~\ref{sec:internal_fidelity}. The selected RealDAE
examples illustrate shadow and background corrections.

\FloatBarrier
\section{Data and Training}
\label{sec:training}
\label{sec:teacher_data}

\subsection{Data and Reviewed Supervision}
The overall data pool contains approximately 2 million synthetic document images and over 700,000
real scans and camera captures. These are pool sizes, not the number of samples used in each run.
Synthetic examples cover controlled geometric and imaging variations; real examples extend coverage
to books, receipts, certificates and photographic content. VLMs and restoration models propose
annotations, followed by Human-in-the-loop review of geometry, masks and appearance. Source images
and their derived views are grouped when forming training and validation splits.

For books, CZUR line-laser scanners provide UV maps. Reviewers inspect sampling grids projected
onto the source image, page boundaries and dewarped renderings, retaining high-quality cases and
correcting unsuitable supervision. These reviewed cases complement synthetic and model-assisted
targets, particularly around curved page boundaries and book gutters.

\subsection{Task Teachers and Quality Refinement}
\label{sec:median}
Task-specific teachers, primarily based on CNN and Transformer architectures, supply inverse UV
fields, illumination, finger segmentation masks, appearance probabilities and mode-specific RGB targets. After
task pretraining, geometry and appearance teachers receive feedback from a frozen DINO-based quality
proxy~\cite{dinov3}, fitted to the human-reviewed quality tiers described in
Section~\ref{sec:quality_evaluation}. Quality refinement retains task-fidelity supervision and gradually introduces the proxy term:
\begin{equation}
L_{\rm every\ teacher}=\epsilon_1 L_{\rm every\ task}+\epsilon_2 \mathrm{ReLU}\bigl(\tau-f_{\mathrm{score}}(\hat P)\bigr)
\label{eq:mos_hinge}
\end{equation}
Here, $\epsilon_1$ and $\epsilon_2$ are scalar coefficients weighting the task-fidelity and quality-proxy terms, respectively. $\hat P$ denotes the teacher model's predicted output, $f_{\mathrm{score}}$ is a frozen scoring model, and $\tau$ is a quality target. The ReLU turns the proxy into a
one-sided penalty: it is active only when the predicted quality falls below $\tau$, and scores at or
above $\tau$ incur no penalty, so the teacher follows the task loss alone. Gradients propagate through
the input of $f_{\mathrm{score}}$, not its parameters. The task terms constrain content and geometry while the
proxy supplies preference-oriented feedback. During development, refining teachers before distillation was easier
to optimize than directly applying this feedback to the compact student. 

\begin{figure}[htbp]
\centering
\begin{tikzpicture}[node distance=5mm,box/.style={draw=czurblue,rounded corners,fill=czurlight,text width=3.00cm,minimum height=1.15cm,align=center,font=\small},arr/.style={-{Stealth},thick,draw=czurblue}]
\node[box] (pre) {Task teachers\\Pretraining};
\node[box,right=of pre] (mos) {Human quality tiers\\Proxy-guided refinement};
\node[box,right=of mos] (frozen) {Freeze teachers\\Structured targets};
\node[box,right=of frozen] (student) {Distill DocPriorNet\\Freeze it; train CMUNet};
\draw[arr] (pre)--(mos);
\draw[arr] (mos)--(frozen);
\draw[arr] (frozen)--(student);
\end{tikzpicture}
\caption{Training sequence. Quality feedback refines task teachers before their outputs supervise
the two-stage student. Teachers and quality proxies are not used in deployed inference.}
\label{fig:training_order}
\end{figure}
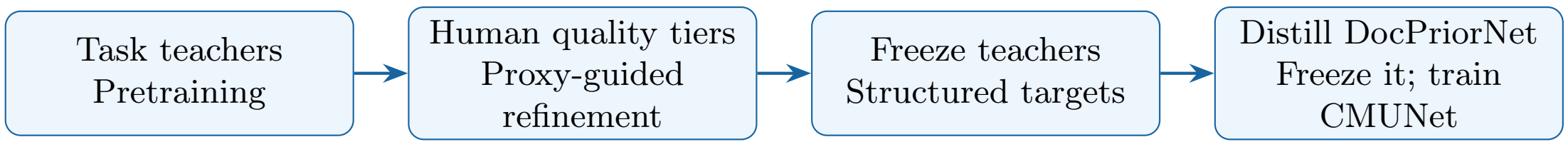

\subsection{Two-stage Student Distillation}
\label{sec:distillation}
\paragraph{DocPriorNet.}
The shared backbone and four heads are optimized jointly by task
distillation~\cite{hinton2015distilling}. The UV objective combines coordinate error, first- and
second-order differences and boundary supervision, including meaningful coordinates outside the
visible crop. Illumination uses L1 regression; finger segmentation combines class-weighted binary
cross-entropy and soft Dice loss~\cite{dice2016}, with empty-mask examples retained. Appearance
classification transfers the teacher's complete seven-class probabilities using
KL divergence. With each term normalized over its valid elements,
the objective is
\begin{equation}
\begin{aligned}
L_{\rm Stage1}={}&\lambda_1 L_{\rm uv}+\lambda_2 L_{\rm grad}
+\lambda_3 L_{\rm curve}+\lambda_4 L_{\rm boundary}\\
&+\lambda_5 L_{\rm shadow}+\lambda_6 L_{\rm BCE}
+\lambda_7 L_{\rm Dice}+\lambda_8 L_{\rm cls}.
\end{aligned}
\label{eq:s1loss7}
\end{equation}
Here, $\lambda_1,\ldots,\lambda_8$ are the weights of the corresponding loss terms.
UV loss is applied only where eligible geometric supervision is available; other tasks use their
corresponding valid targets. In particular, extrapolated UV coordinates are not clamped to the
input domain.

\paragraph{CMUNet.}
We then freeze DocPriorNet and train mode-conditioned RGB restoration. Inputs, illumination priors,
masks and teacher RGB targets share one coordinate frame; the restoration training pairs need not
undergo geometric dewarping. The source--deshadow blend and residual follow
Equation~\ref{eq:alpha}. For a teacher target and student prediction, the loss is
\begin{equation}
L_{\rm Stage2\ R1}=\eta_1 L_{\rm rgb}+\eta_2 L_{\rm mse}+\eta_3 L_{\rm grad}
+\eta_4 L_{\rm core}+\eta_5 L_{\rm ring}.
\label{eq:r1loss}
\end{equation}
Here, $\eta_1,\ldots,\eta_5$ are scalar coefficients that weight the corresponding loss terms.
The first three terms measure mean absolute RGB error, mean squared error and first-order gradient
differences. Region-normalized L1 losses emphasize the repair core and its surrounding ring. The
ring is formed by dilating the target mask by five pixels in the $512^2$ mask frame and subtracting
the core; the network receives the undilated mask. Pairs without requested repair explicitly use a
zero mask, including already repaired inputs. Losses exclude padding. Teacher networks supply all
distillation targets; the student does not receive a direct quality-proxy loss in this stage.

\FloatBarrier

\section{Conclusion}
\label{sec:conclusion}
CzurDoc combines low-resolution multitask perception with original-image rectification and
mode-conditioned restoration. Shared priors, a consistent coordinate path and sparse
experts support different rendering goals within one pipeline. The reported OCR comparisons show
gains from geometric preprocessing, while internal fidelity checks and unseen RealDAE examples
provide complementary appearance evidence.

This report documents the Small release. Future work will broaden evaluation across document types,
capture conditions and downstream applications, and may include the release of a smaller
\texttt{czur\_doc\_tiny} model aimed at edge deployment. We thank prior work in document imaging,
OCR and restoration, and welcome feedback and failure cases through the accompanying Hugging Face
and GitHub repositories.

\bibliographystyle{abbrv}
\bibliography{bibliography/sample}

\end{document}